\pdfoutput=1
\documentclass{article}

\usepackage{microtype}
\usepackage{graphicx}
\usepackage{subcaption}
\usepackage{booktabs}
\usepackage{multirow}
\usepackage{xcolor}
\usepackage{colortbl}
\usepackage{xspace}
\usepackage{hyperref}

\usepackage[preprint]{icml2027}
\hypersetup{pdfsubject={}}

\usepackage{amsmath}
\usepackage{amssymb}
\usepackage{mathtools}
\usepackage[capitalize,noabbrev]{cleveref}

\newcommand{\Splice}{\mbox{\textsc{Splice}}\xspace}%
\definecolor{splicetint}{HTML}{E6F5EF}%
\definecolor{splicesec}{HTML}{5A6570}%
\newcommand{\ci}[1]{\mbox{\scriptsize\textcolor{splicesec}{[#1]}}}%
\newcommand{\grp}[1]{\textcolor{splicesec}{\emph{#1}}}%
\newcommand{\ours}{\rowcolor{splicetint}}%
\newcommand{\phead}[1]{\par\vspace{3pt}\noindent\textbf{#1}\hspace{0.8em}\ignorespaces}%

\makeatletter
\newcommand{\affiliationline}{\vskip 0.07in{\centering\stepcounter{@affiliationcounter}%
  \forloop{@affilnum}{1}{\value{@affilnum} < \value{@affiliationcounter}}{%
    \ifnum\value{@affilnum}>1 \qquad\fi\textsuperscript{\arabic{@affilnum}}\csname @affilname\the@affilnum\endcsname}\par}}
\makeatother

\icmltitlerunning{\textsc{Splice}: Vision-Language Models Share Perception, Not Reasoning}

\begin{document}

\twocolumn[
  \icmltitle{\textsc{Splice}:  Vision-Language Models Share Perception, Not Reasoning}

  \begin{icmlauthorlist}
    \icmlauthor{Qiang Zhou}{pitt}
    \icmlauthor{Heng Zhang}{cmu}
    \icmlauthor{Jingtong Hu}{pitt}
  \end{icmlauthorlist}

  \icmlaffiliation{pitt}{University of Pittsburgh}
  \icmlaffiliation{cmu}{Carnegie Mellon University}
  \affiliationline

  \icmlkeywords{vision-language models, model stitching, representation similarity, key-value cache}

  \vskip 0.3in
]

\makeatletter
\renewcommand{\printAffiliationsAndNotice}[1]{\global\icml@noticeprintedtrue}
\makeatother
\printAffiliationsAndNotice{}

\begin{abstract}
  Independently trained vision-language models (VLMs) come to represent the world alike, but similarity does not say whether one model can continue a computation that another has begun.
  We test this on video question answering with closed-form linear maps alone: a source VLM watches the video, and a frozen target from another family answers without seeing a pixel.
  A target accepts the source's hidden state anywhere in the first third of its depth, but the third that follows, where it relates the frames to one another, it has to compute for itself.
  \Splice therefore stops the source after a third of its layers, maps one hidden state into the target, and lets the target run the rest.
  With \Splice and sources from four families, an 8B target keeps 79--97\% of the gain it gets from watching the video itself on VSI-Bench and RoboMME; prior closed-form transfer of its key-value cache, layer by layer, keeps 34--72\%.
  One 2B source serves four targets from three families, up to 32B, and three answer as well as when they watch the video themselves.
  The target sets where the models meet and the source sets how much is kept; neither similarity nor predictability marks the boundary.
  With the source's state, the target even answers questions that the source itself gets wrong.
  VLMs thus share what they perceive, up to a linear map, but not the computation that follows: a small model can watch once, and larger models from other families can think.
\end{abstract}

\section{Introduction}
\label{sec:intro}

Dozens of open vision-language models now exist: Qwen3-VL~\cite{qwen3vl}, InternVL3.5~\cite{wang2025internvl35}, Gemma~3~\cite{gemma3} and SmolVLM2~\cite{smolvlm} differ in vision encoder, language model, training data and recipe.
Work on representation similarity finds that such networks nonetheless come to represent the world alike~\cite{kornblith2019similarity,huh2024platonic}, but a similarity score does not say whether one model can \emph{use} what another has computed.
Model stitching asks exactly that~\cite{lenc2015understanding,bansal2021revisiting,csiszarik2021similarity}: it joins the bottom of one network to the top of another through a layer trained for each pair.
Between text-only language models, a rotation and a scale carry the hidden state of a single token from one family to another~\cite{cheng2026platoskey}.

\begin{figure}[t]
  \centering
  \includegraphics[width=\columnwidth]{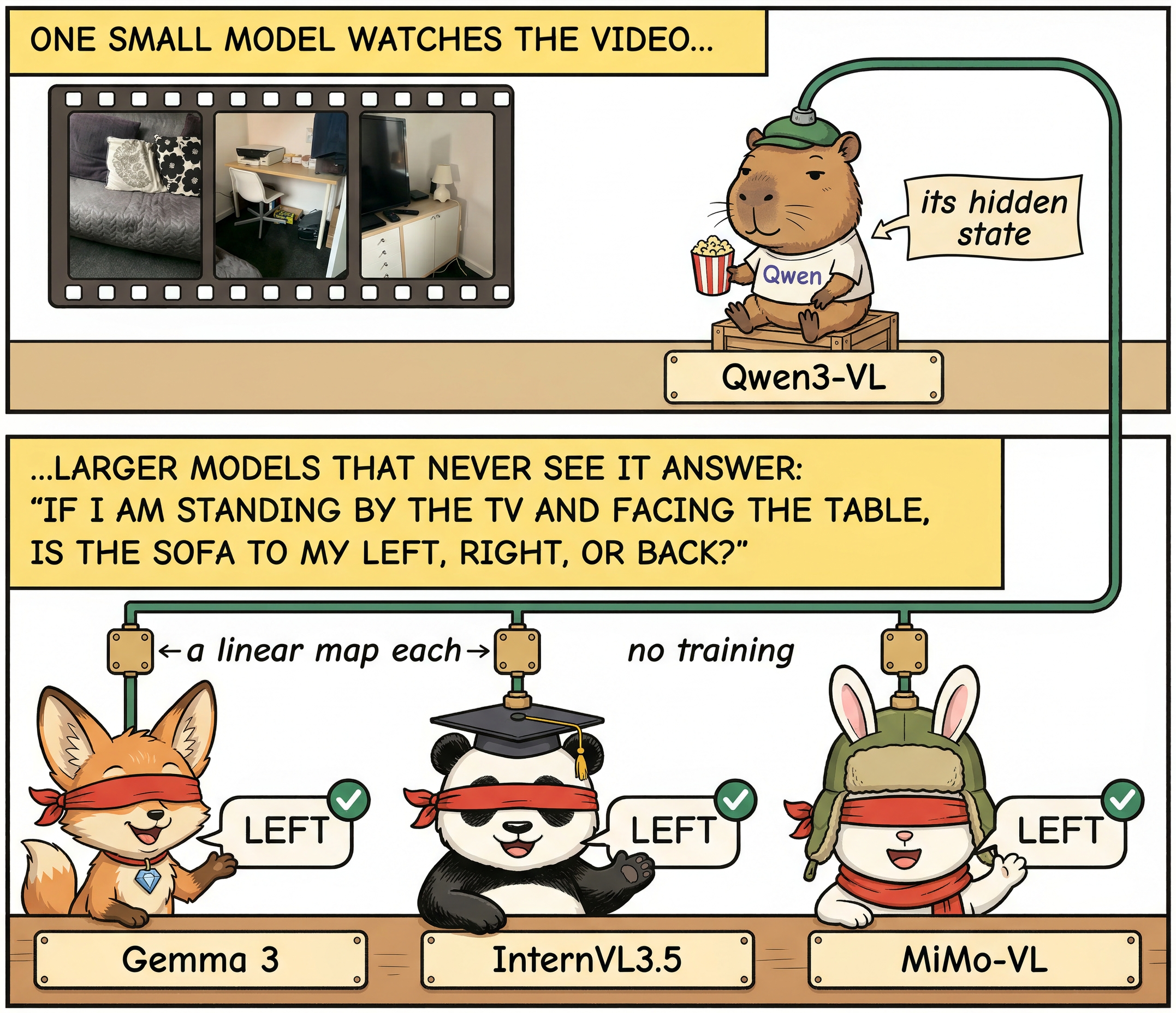}
  \caption{\textbf{One model watches, several think.} A small Qwen3-VL 2B model watches the video and runs a third of its layers; \Splice carries its hidden state, through one closed-form linear map per target, into larger models of other families, which answer without seeing a pixel. Schematic, around a VSI-Bench question; accuracies are in \cref{tab:families,tab:targets}.}
  \label{fig:teaser}
  \vspace{-20pt}
\end{figure}

\begin{figure*}[t]
  \centering
  \includegraphics[width=\textwidth]{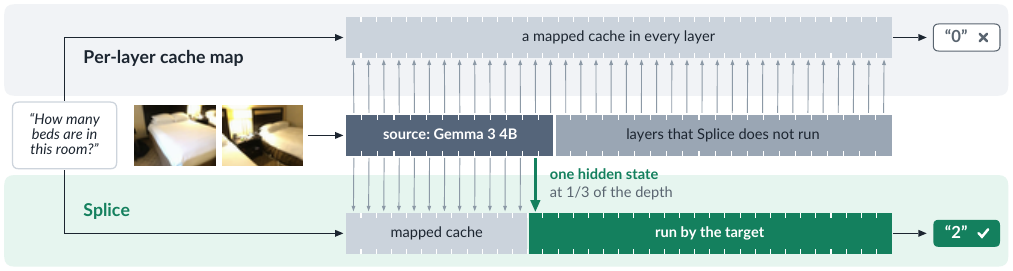}
  \caption{\textbf{Splicing two models.}
    A source VLM watches the video (centre band; layers run left to right); the target, Qwen3-VL 8B, never runs its vision encoder.
    \emph{Above the source:} a per-layer cache map predicts the target's keys and values in every layer, and the target answers this VSI-Bench question wrongly.
    \emph{Below the source:} \Splice stops the source after a third of its layers and carries one hidden state through a closed-form ridge map into the target at one third of its depth; the target computes every layer from there on and answers right.}
  \vspace{-8pt}
  \label{fig:overview}
\end{figure*}

We ask how far into a model this sharing reaches, for full VLMs from different families on a whole video, using closed-form linear maps alone.
A source model has processed a video; a target model must answer questions about that video without running its own vision encoder (\cref{fig:teaser,fig:overview}).
Such a source is often already at work: a small model watches continuously and hands only the hard questions to a larger one~\cite{zhou2026baton}, which would otherwise have to watch the whole video again.
The target never sees a pixel and nothing is trained, so whatever it knows about the video has passed through the source and is shared between the two models up to a linear map.
Thousands of video tokens change hands, and the target's layers must still relate them to one another.
This raises two questions:

\textbf{Where do VLMs from different families meet, and what must the target still compute itself?}

Cross-model cache transfer offers a first answer~\cite{heo2026crossmodel,qu2026cachebridge,li2026universal,khare2026think}, and a way to probe the target layer by layer.
A closed-form map, fitted per layer, turns the source's keys and values into keys and values the target attends to.
The target does read them, but much is lost.
On VSI-Bench~\cite{yang2025thinking}, a Qwen3-VL 8B target that reads the mapped cache of Qwen3-VL 2B keeps half of the gain it gets from watching the video itself and scores below the 2B model that wrote the cache; with sources from other families it keeps less still.

\textbf{The loss sits in the target's middle third.}
We give the target back its own keys and values, one third of its layers at a time.
Restoring the middle third, and keeping the mapped cache elsewhere, recovers about 90\% of that gain for sources from three families; restoring the bottom or the top third recovers little (\cref{fig:middle}).
This third is where the target relates the frames to one another: without attention between frames there, it loses half of its video gain (\cref{fig:crossframe}).
Its keys and values must fit one another across a band of layers, and per-layer maps with rescaled values or trained by distillation still recover less than the target's own computation.
The middle has to be computed, not predicted.

\Splice follows from this finding (\cref{fig:overview}).
It hands over a hidden state instead of a cache: the source stops after a third of its layers, a ridge map fitted on unlabeled videos carries its residual stream into the target's residual stream at one third of the target's depth, and the target computes every layer from there on.
Every map is solved in closed form; the target never runs its vision encoder, and the source never runs its upper two thirds.

The splice works across families and sizes.
On held-out scenes, a Qwen3-VL 8B target keeps 79--97\% of its own video gain with sources from four families on VSI-Bench and the robot-memory benchmark RoboMME~\cite{robomme}, where per-layer cache mapping keeps 34--72\% (\cref{tab:families}).
It beats per-layer maps trained by distillation, and it carries to six more targets of 7B to 38B parameters.
A 2B source is enough for much larger ones: InternVL3.5 14B, Qwen3-VL 32B and GLM-4.6V-Flash~\cite{glm4v} answer as well as when they watch the video themselves, and the 32B target is 7 points more accurate than the 2B model whose state it reads (\cref{tab:targets}).
On RoboMME the 8B target beats every source watching the video itself and answers almost half of the questions that a source gets wrong (\cref{tab:rescue}): a source sees more than it says.

\textbf{The place is not a tuned layer but a boundary, and the target sets it}: entering anywhere in the target's first third costs nothing, entering later costs 4 to 12 points, and the curve is the same for sources from different families (\cref{fig:depth}).
Neither similarity nor predictability marks it: both peak near the input, far below the boundary, where entering gains nothing.
At the boundary the map explains under a third of the target's variance on VSI-Bench: what the models share is small in variance and large in function.

Convergence thus has a depth.
VLMs from different families share what they perceive, up to a linear map, and part ways in the computation that follows; perception and reasoning can therefore come from different models.
A large model need not watch: its vision encoder and, on the video, the first third of its layers repeat what a 2B model has already computed, so a small model can watch once and larger models from other families can think (\cref{fig:teaser}).

In summary, we (1)~locate where a handover between VLMs from different families fails, in the target's middle third (\cref{sec:middle}); (2)~introduce \Splice, a training-free stitch of full VLMs in which the source runs a third of its layers and the target the rest (\cref{sec:splice}); and (3)~show that it holds across four source families, seven targets and two benchmarks (\cref{sec:experiments}).
Open VLMs thereby become composable with no training: joining two takes only unlabeled videos, and replacing the reasoner only new maps (\cref{sec:discussion}).

\section{Related Work}
\label{sec:related}

Model stitching joins the bottom of one network to the top of another and reads the accuracy as a measure of their compatibility~\cite{lenc2015understanding,bansal2021revisiting,csiszarik2021similarity,mai2026revisiting,chen2025transferring}; the stitch can be a single linear projection~\cite{merullo2023linearly} or need no training~\cite{moschella2023relative,maiorca2023latent}.
Similarity indices suggest that models trained on different data converge toward a shared representation~\cite{kornblith2019similarity,huh2024platonic,maniparambil2024vision}, and Plato's Key~\cite{cheng2026platoskey} moves a single hidden state between text-only language models of different families with a rotation and a scale, best at 22--38\% of the depth.
Within one model, the middle layers tolerate skipping and reordering~\cite{sun2025painters,lad2025remarkable}, give the best features~\cite{skean2025layer} and are where language models are most alike~\cite{cheng2025emergence}.
Cross-model cache transfer lets a model read another model's key-value cache through a map~\cite{heo2026crossmodel,qu2026cachebridge,li2026universal,khare2026think,zhou2026baton}, and language models also fuse caches~\cite{fu2026cache} or pass a single activation~\cite{ramesh2025communicating}; all work layer by layer or at one position, and all but Baton on text.
\Splice stitches two full VLMs from different families in closed form and tests convergence by function rather than similarity, over a whole video.

\vspace{-1.5pt}%
\section{Setting}
\label{sec:setting}

\phead{Source and target.}
A source model $S$ with $L_S$ decoder layers encodes a video into $n$ visual rows.
A target model $T$ with $L_T$ layers must answer a question about this video without running its own vision encoder.
We write $x^{S}_{l}(i)$ and $x^{T}_{l}(i)$ for the residual-stream input of layer $l$ at visual row $i$, and $k^{T}_{l}(i), v^{T}_{l}(i)$ for the target's keys (before the rotary embedding) and values.
Both models see the same frames; each visual row of the target is aligned with the source rows that cover the same image patch by area pooling over the source's grid.
The target encodes the question.

\phead{Per-layer cache map.}
The natural way to hand a video over is to hand over its cache.
For each target layer $l$, a ridge map predicts $k^{T}_{l}$ and $v^{T}_{l}$ from the source's keys and values at the two source layers of matching relative depth, and the target attends to the predicted cache while it encodes the question.
This is the closed-form recipe of cross-model cache transfer~\cite{heo2026crossmodel}, applied to visual rows; it is our baseline throughout.

\phead{Fitting.}
All maps in this paper are ridge regressions solved in closed form,
$W = (Z^{\top}Z + \lambda\,c\,\bar{I})^{-1} Z^{\top} Y$, where $Z$ stacks source features with a constant column, $Y$ the target quantity, $c = \operatorname{tr}(Z^{\top}Z)/d$ normalizes the penalty by the mean diagonal over the $d$ columns of $Z$, $\bar{I}$ leaves the bias unpenalized, and $\lambda$ is chosen on held-out calibration videos.
Calibration runs both models on videos only, never on questions or answers, and accumulates the Gram matrices in fp64.
Nothing is trained by gradient descent.

\phead{Measure.}
We report accuracy and the share of the target's own video gain that a method keeps,
\begin{equation}
  \kappa = \frac{\mathrm{acc} - \mathrm{acc}_{\text{none}}}{\mathrm{acc}_{\text{own}} - \mathrm{acc}_{\text{none}}},
  \label{eq:kappa}
\end{equation}
where \emph{none} is the target without the video (on RoboMME, with the current frame only) and \emph{own} is the target watching the video itself.
$\kappa = 0$ means the handed-over video is of no use; $\kappa = 100\%$ means it is as good as the target's own view.
Intervals are 95\% bootstrap intervals over scenes (VSI-Bench) or episodes (RoboMME), paired across methods.

\phead{Benchmarks.}
\emph{VSI-Bench}~\cite{yang2025thinking} asks spatial questions about indoor scan videos, such as object counts, distances, sizes and the order in which objects appear; we use 64 frames per video (about 9,600 visual rows for the target) and zero-shot models.
We split its scenes into 133 calibration scenes and 155 evaluation scenes with 2,416 questions.
All design decisions were made on 30 of the calibration scenes (951 questions, the \emph{development} scenes); the configuration was then frozen and run once on the evaluation scenes.
\emph{RoboMME}~\cite{robomme} tests the memory of robot policies across 16 manipulation tasks, where the right action depends on what happened earlier in the episode; we test on 1,647 multiple-choice decisions with task-tuned models and calibrate on histories from training episodes.
The configuration found on VSI-Bench is carried to RoboMME and to every other model pair without change.

\phead{Models.}
The main target is Qwen3-VL 8B~\cite{qwen3vl} with 36 layers.
Sources are Qwen3-VL 2B and three models from other families: InternVL3.5 2B~\cite{wang2025internvl35}, which pairs its own vision encoder with a Qwen3 language model, and Gemma~3 4B~\cite{gemma3} and SmolVLM2 2.2B~\cite{smolvlm}, which differ from Qwen3-VL in both.
We also change the target: InternVL3.5 8B on RoboMME and, on VSI-Bench, MiMo-VL 7B~\cite{mimovl} and GLM-4.6V-Flash~\cite{glm4v}, whose language models come from outside the Qwen family, and the larger InternVL3.5 14B, Qwen3-VL 32B and InternVL3.5 38B.

\section{Cache Mapping Loses the Middle}
\label{sec:middle}

\begin{figure}[t]
  \centering
  \includegraphics[width=\columnwidth]{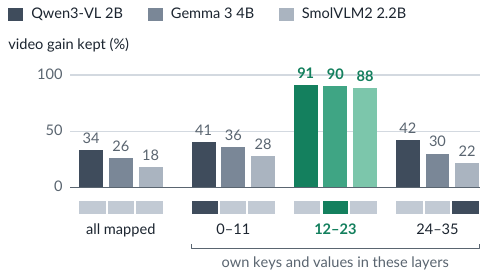}
  \caption{\textbf{What a per-layer cache map loses sits in the target's middle third.}
    Qwen3-VL 8B target on VSI-Bench development scenes; bars give the share of the target's own video gain kept ($\kappa$) for three sources. \emph{All mapped} is the per-layer cache map; each other group gives one third of the target's 36 layers (the dark segment of the strip) its own keys and values and keeps the mapped cache elsewhere.}
  \label{fig:middle}
  \vspace{-4pt}
\end{figure}

How much of the video does a per-layer cache map deliver, and where is the rest lost?
On the development scenes, the per-layer map keeps 34\% of the target's own video gain with a Qwen3-VL 2B source, 26\% with Gemma~3 and 18\% with SmolVLM2 (51\%, 39\% and 34\% on the evaluation scenes; \cref{tab:families}).
To locate the loss, we give the target its own keys and values in one third of its layers at a time and keep the mapped cache in the other two thirds.
This uses the target's own pass over the video and serves as a diagnosis, not a method.\looseness=-1

\phead{The middle third carries almost all of the loss.}
Restoring layers 12--23 lifts the share kept to 91\%, 90\% and 88\% for the three sources (\cref{fig:middle}).
Restoring layers 0--11 or 24--35 lifts it to 22--42\%, at most 10 points above the per-layer map.
For every source the middle beats either end by 13.0 to 17.7 points of accuracy, and the 95\% intervals of all six differences start above 8.7.
The pattern does not depend on the family of the source: a per-layer map from another family starts lower, but restoring the middle closes the gap to within three points.

\phead{Within the middle, keys and values must agree.}
Over all layers, keys matter more than values (\cref{tab:kv}): the target's own keys keep 40--61\% and its own values 22--44\%.
Within the middle third neither suffices.
For the three sources, the target's own keys alone keep 31--54\% and its own values alone 22--40\%, against 88--91\% for both: together they recover at least twice what the two recover separately.
Half of the band does not suffice either (layers 12--17 keep 60--69\%, layers 18--23 39--59\%).
A per-layer map predicts the keys and the values of each layer separately, and the middle does not tolerate the mismatch.

\begin{table}[t]
  \caption{\textbf{What the target needs of its own.} Share of the target's own video gain kept ($\kappa$, \%) when part of the mapped cache is replaced by the target's own keys (K) and values (V); VSI-Bench development scenes, Qwen3-VL 8B target.}
  \label{tab:kv}
  \centering
  \small
  \setlength{\tabcolsep}{3pt}
  \begin{tabular}{lccc}
    \toprule
    target's own & Qwen3-VL & Gemma 3 & SmolVLM2 \\
    \midrule
    nothing (per-layer map) & 34 & 26 & 18 \\
    K, all layers           & 61 & 48 & 40 \\
    V, all layers           & 44 & 28 & 22 \\
    \ours K and V, layers 12--23 & \textbf{91} & \textbf{90} & \textbf{88} \\
    \midrule
    K, layers 12--23        & 54 & 35 & 31 \\
    V, layers 12--23        & 40 & 25 & 22 \\
    K and V, layers 12--17  & 69 & 65 & 60 \\
    K and V, layers 18--23  & 59 & 44 & 39 \\
    \bottomrule
  \end{tabular}
\end{table}

\begin{figure}[t]
  \centering
  \includegraphics[width=\columnwidth]{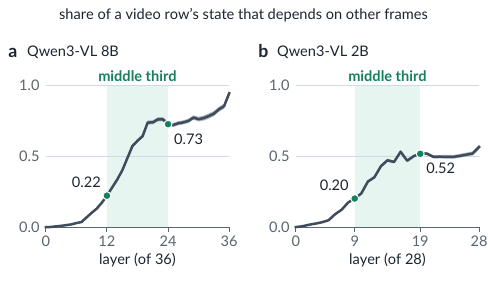}
  \caption{\textbf{The middle third is where frames are related.}
    Share of the state of the video rows that depends on other frames, at the input of each layer, in each model's own pass over the video: the squared change of the rows when frames cannot read one another, over the variance of the rows (52 VSI-Bench evaluation scenes; bands are 95\% intervals).}
  \label{fig:crossframe}
  \vspace{-3pt}
\end{figure}

\phead{The middle third is where the target relates frames.}
What does the target compute there?
We repeat its own pass with the attention edges between frames removed and measure how far the video rows move, relative to their variance (\cref{fig:crossframe}).
At layer 12, where the middle third begins, 22\% \ci{21.7, 22.6} of the state of the video rows depends on other frames; at layer 24, where it ends, 73\% \ci{71.3, 74.1}.
The 28-layer Qwen3-VL 2B follows the same course over its own depth: 20\% at layer 9 and 52\% at layer 19.
The target's answers depend on these edges: without them in the middle third it loses 15.9 points \ci{13.3, 18.5} on VSI-Bench, 52\% of its video gain, against 3.7 points in the first third and 0.1 in the last.
The question reads the video in the same layers: hidden from the question there, the video rows cost 20.9 points \ci{17.1, 24.4}, and about 2 points in either other third.
Up to one third of the depth a video row mostly describes its own frame; the middle third turns the rows into a state of the whole video.

\begin{table*}[t]
  \caption{\textbf{Sources from four families, one Qwen3-VL 8B target.} Accuracy of the source answering from the video itself (\emph{alone}), of the target reading a per-layer cache map, and of the target with \Splice. $\Delta$: \Splice minus the per-layer map, with 95\% interval. $\kappa$: share of the target's own video gain kept by the per-layer map and by \Splice. Target alone: 32.0 / 62.1 on VSI-Bench and 81.3 / 88.8 on RoboMME, without / with the video.}
  \label{tab:families}
  \centering
  \small
  \setlength{\tabcolsep}{3.3pt}
  \begin{tabular}{l ccccc c ccccc}
    \toprule
    & \multicolumn{5}{c}{VSI-Bench} && \multicolumn{5}{c}{RoboMME} \\
    \cmidrule{2-6} \cmidrule{8-12}
    source & alone & per-layer & \Splice & $\Delta$ & $\kappa$ && alone & per-layer & \Splice & $\Delta$ & $\kappa$ \\
    \midrule
    Qwen3-VL 2B    & 56.7 & 47.5 & \textbf{61.1} & $+13.6$ \ci{11.4, 15.9} & 51\,$\to$\,\textbf{97\%} && 84.0 & 86.3 & \textbf{88.2} & $+1.9$ \ci{0.9, 2.9} & 67\,$\to$\,\textbf{93\%} \\
    InternVL3.5 2B & 53.6 & 45.7 & \textbf{57.1} & $+11.5$ \ci{9.2, 13.9} & 45\,$\to$\,\textbf{84\%} && 84.0 & 86.7 & \textbf{87.9} & $+1.2$ \ci{0.2, 2.1} & 72\,$\to$\,\textbf{88\%} \\
    Gemma 3 4B     & 18.3$^\dagger$ & 43.6 & \textbf{57.4} & $+13.8$ \ci{11.4, 16.3} & 39\,$\to$\,\textbf{84\%} && 83.8 & 86.2 & \textbf{87.9} & $+1.6$ \ci{0.7, 2.6} & 66\,$\to$\,\textbf{88\%} \\
    SmolVLM2 2.2B  & 28.3 & 42.3 & \textbf{55.7} & $+13.3$ \ci{10.8, 15.8} & 34\,$\to$\,\textbf{79\%} && -- & -- & -- & -- & -- \\
    \bottomrule
  \end{tabular}
  \par\smallskip
  {\scriptsize $^\dagger$Gemma~3 often answers VSI-Bench in a format the scorer does not accept (``Two'', ``Cannot determine'').}
\end{table*}

\phead{The middle has to be computed, not predicted.}
The early and late layers tolerate a predicted cache.
The middle needs keys and values that fit one another over a whole band of layers, which is what a model obtains when it computes them from one state.
A better map does not close the gap: with rescaled values or trained by distillation, per-layer maps recover part of the loss and stay below a target that computes the band itself (\cref{sec:families,sec:ablation}).
This suggests a different handover: give the target a single state at the start of its middle and let it compute from there, instead of predicting the cache of every layer.

\section{\Splice}
\label{sec:splice}

\Splice turns the findings of \cref{sec:middle} into one design (\cref{fig:overview}): below the splice layer the per-layer cache map suffices, and from the splice layer on the target receives one state and computes its keys and values itself.

\phead{Hidden map.}
At a splice layer $p$, a ridge map carries the source's hidden state into the target's residual stream,
\begin{equation}
  \hat{x}^{T}_{p}(i) = W^{\top}\big[\,x^{S}_{s}(i);\; x^{S}_{s+1}(i);\; 1\,\big],\qquad s = \lfloor p\,L_S/L_T \rfloor ,
  \label{eq:hmap}
\end{equation}
fitted like every other map in closed form on calibration videos.
Ridge regression shrinks its predictions toward the mean, so we rescale them about their mean $\hat{\mu}$ to the total variance of the target's own states,
\begin{equation}
  \tilde{x}^{T}_{p} = \hat{\mu} + \gamma\,(\hat{x}^{T}_{p} - \hat{\mu}),\qquad \gamma = \big(\operatorname{tr}\Sigma_{x^{T}_{p}} / \operatorname{tr}\Sigma_{\hat{x}^{T}_{p}}\big)^{1/2},
  \label{eq:rescale}
\end{equation}
with both traces measured on calibration videos.

\phead{The target computes the rest.}
From $\tilde{x}^{T}_{p}$ the target runs its own layers $p, \dots, L_T-1$ on the visual rows, so the keys and values of all these layers descend from one state through the target's own computation, with attention across the whole video.
The layers below $p$ keep the per-layer cache map, with each value head rescaled by the same variance rule; keys are not rescaled.
The question rows are computed natively in all layers and attend to this mixed cache.
We use $p = \operatorname{round}(L_T/3)$ for every source and target, layer 12 of the 36-layer Qwen3-VL 8B, so the target computes the third that \cref{sec:middle} found to carry the loss and the third above it.
One third is not a tuned value: every earlier layer gives the same accuracy, and every later one costs (\cref{sec:depth}).
In a \emph{middle-only} variant the target stops at layer $p+w-1$, $w = \operatorname{round}(L_T/3)$, and reads the per-layer map above it; we use it to separate the middle third from the layers above it (\cref{sec:depth,sec:ablation}).

\phead{What each model runs.}
The target never runs its vision encoder and, on the visual rows, runs its layers from $p$ on, two thirds of its depth.
The source runs up to layer $s+1$ and no further, 11 of the 28 layers of Qwen3-VL 2B: the hidden map reads layers $s$ and $s+1$, and the per-layer maps of the layers below $p$ read source layers of the same relative depth.\looseness=-1

\section{Experiments}
\label{sec:experiments}

If VLMs share what they perceive but not the computation that follows, four consequences can be tested, and the experiments take them in turn: a state from any family lets the target carry on (\cref{sec:families}); where the splice can enter depends on the target, not on the source (\cref{sec:depth}); the target draws from a source's state what the source itself does not (\cref{sec:source}); and computing the middle beats a better map of it, trained maps included (\cref{sec:ablation}).
Unless stated otherwise, every number in this section comes from held-out evaluation scenes or episodes.

\subsection{Splicing Works Across Families and Targets}
\label{sec:families}

We keep the target, the splice layer and every setting fixed and change only the source; the maps are refitted for each source on the same calibration videos (\cref{tab:families}).

\phead{Splicing beats cache mapping in every family.}
On VSI-Bench, \Splice is 11.5 to 13.8 points above the per-layer map for every source, and the gain is as large across families as within the Qwen3-VL family.
With the Qwen3-VL 2B source the target is level with its own pass ($-1.0$ \ci{\textminus 2.6, 0.6}).
On RoboMME the per-layer map already keeps 66--72\%, and \Splice adds 1.2 to 1.9 points, lifting every source to within a point of the target's own pass.
With rescaled values the per-layer map closes part of the gap, and \Splice stays above it for every source: by 8.3 to 10.5 points on VSI-Bench and by 0.9 to 1.6 on RoboMME.
On the open-domain web videos of Video-MME~\cite{fu2025videomme}, splicing is 10.2 to 13.9 points above the per-layer map for all four sources.
On the long videos of LongVideoBench~\cite{wu2024longvideobench}, with maps fitted on Video-MME videos and used unchanged, \Splice is 12.3 points above the per-layer map \ci{9.7, 14.9} and 2.9 points above the source answering by itself \ci{0.2, 5.5}.

\begin{figure}[t]
  \centering
  \includegraphics[width=\columnwidth]{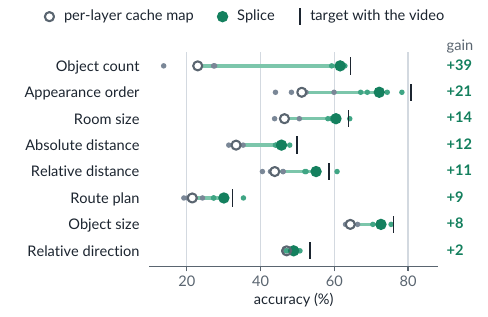}
  \caption{\textbf{The gain is largest where the whole video has to be put together.} VSI-Bench accuracy by question type, Qwen3-VL 8B target. Rings and filled dots: per-layer cache map and \Splice, mean over the four sources of \cref{tab:families}; small dots: each source; vertical tick: the target watching the video itself. \emph{Gain}: \Splice minus the per-layer cache map, in points.}
  \label{fig:bytype}
  \vspace{-7pt}
\end{figure}

\phead{The language model need not be shared.}
InternVL3.5 builds on a Qwen3 language model; Gemma~3 and SmolVLM2, built on SmolLM2, change the language-model family as well: Gemma~3 keeps as much of the target's video gain as InternVL3.5 does (84\%), and SmolVLM2 keeps 79\%.

\phead{The gain is largest where the video has to be put together.}
\Cref{fig:bytype} splits the gain of \Splice over the per-layer map on VSI-Bench by question type.
Counting objects and ordering their first appearance require evidence from many frames, and they gain most: 39 and 21 points on average over the four sources, and at least 35 and 17 for every source.
Distances, sizes and route plans gain 8 to 14 points.
Questions about the relative direction of objects, where the per-layer map is already within 7 points of the target's own view, gain 2.
With \Splice the target comes within 9 points of its own view in every type.

We now change the target and keep everything else: the splice sits at one third of the new target's depth (\cref{tab:targets}).

\begin{table}[t]
  \caption{\textbf{Six more targets, same configuration.} Accuracy of the target reading a per-layer cache map, of the target with \Splice, and of the target watching the video itself (\emph{own}). $\Delta$: \Splice minus the per-layer map, with 95\% interval. Without the video, InternVL3.5 8B scores 80.8, GLM-4.6V-Flash 30.8, InternVL3.5 14B 36.1, Qwen3-VL 32B 32.9 and InternVL3.5 38B 37.6.}
  \label{tab:targets}
  \centering
  \small
  \setlength{\tabcolsep}{3.2pt}
  \begin{tabular}{lcccc}
    \toprule
    source & per-layer & \Splice & $\Delta$ & own \\
    \midrule
    \multicolumn{5}{l}{\grp{InternVL3.5 8B target, RoboMME}} \\
    Gemma 3 4B     & 83.4 & \textbf{87.8} & $+4.4$ \ci{3.1, 5.8} & 89.1 \\
    InternVL3.5 2B & 87.0 & \textbf{88.9} & $+1.9$ \ci{0.9, 3.0} & 89.1 \\
    \midrule
    \multicolumn{5}{l}{\grp{MiMo-VL 7B target, VSI-Bench}} \\
    Qwen3-VL 2B    & 25.4 & \textbf{31.8} & $+6.4$ \ci{4.6, 8.3} & 33.5 \\
    \midrule
    \multicolumn{5}{l}{\grp{GLM-4.6V-Flash target, VSI-Bench}} \\
    Qwen3-VL 2B    & 33.7 & \textbf{40.3} & $+6.6$ \ci{4.8, 8.5} & 40.3 \\
    InternVL3.5 2B & 34.1 & \textbf{39.3} & $+5.1$ \ci{3.6, 6.8} & 40.3 \\
    Gemma 3 4B     & 33.5 & \textbf{39.1} & $+5.6$ \ci{3.9, 7.5} & 40.3 \\
    SmolVLM2 2.2B  & 32.7 & \textbf{38.2} & $+5.5$ \ci{3.8, 7.2} & 40.3 \\
    \midrule
    \multicolumn{5}{l}{\grp{InternVL3.5 14B target, VSI-Bench}} \\
    InternVL3.5 2B & 50.5 & \textbf{61.4} & $+10.9$ \ci{8.7, 13.0} & 60.5 \\
    \midrule
    \multicolumn{5}{l}{\grp{Qwen3-VL 32B target, VSI-Bench}} \\
    Qwen3-VL 2B    & 52.7 & \textbf{64.0} & $+11.4$ \ci{8.8, 14.0} & 63.6 \\
    \midrule
    \multicolumn{5}{l}{\grp{InternVL3.5 38B target, VSI-Bench}} \\
    InternVL3.5 2B & 48.7 & \textbf{60.9} & $+12.3$ \ci{9.5, 15.0} & 63.5 \\
    \bottomrule
  \end{tabular}
\end{table}

\phead{Every target gains from computing for itself.}
\Splice beats the per-layer map for all six targets, by 1.9 to 12.3 points.
With InternVL3.5 8B on RoboMME, a Gemma~3 4B source keeps 84\% of the target's video gain and ends 3.9 points above the source itself \ci{2.7, 5.2}; an InternVL3.5 2B source is level with the target's own pass ($-0.2$ \ci{\textminus 1.1, 0.7}) and keeps 98\% of the gain.

\phead{The target's language model need not be a Qwen model.}
MiMo-VL builds on MiMo-7B, a language model pretrained from scratch, and GLM-4.6V-Flash on the GLM-4 9B language model.
With a Qwen3-VL 2B source spliced into it on VSI-Bench, MiMo-VL ends 1.7 points below its own pass over the video \ci{\textminus 3.2, \textminus 0.2}.
GLM-4.6V-Flash is level with its own pass ($+0.0$ \ci{\textminus 1.6, 1.6}): it keeps all of its video gain, where the per-layer map keeps 31\%.
The source's need not be one either: spliced into GLM-4.6V-Flash, the InternVL3.5, Gemma~3 and SmolVLM2 sources keep 89\%, 88\% and 78\% of its video gain, where the per-layer maps keep 35\%, 29\% and 20\%.
Each keeps about what it keeps in Qwen3-VL 8B (84\%, 84\% and 79\%): how much is kept follows the source, not the target.

\phead{Larger targets continue as well.}
The 40-layer InternVL3.5 14B and the 64-layer Qwen3-VL 32B are level with their own pass over the video ($+0.9$ \ci{\textminus 0.4, 2.2} and $+0.4$ \ci{\textminus 1.3, 2.1}), and the 64-layer InternVL3.5 38B keeps 90\% of its video gain, where the per-layer map keeps 43\%.
The two largest are 7.0 \ci{4.8, 9.2} and 7.3 points \ci{4.7, 10.0} above the 2B model that watched the video.

\vspace{5pt}
\subsection{Where Models Meet}
\label{sec:depth}

\begin{figure}[t]
  \centering
  \includegraphics[width=\columnwidth]{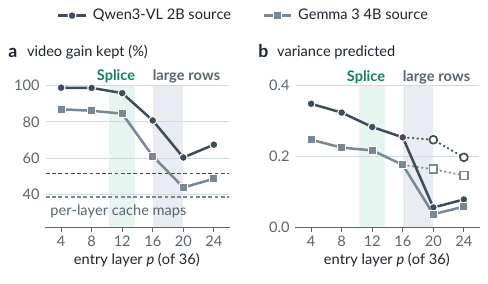}
  \caption{\textbf{The target sets a boundary.} Qwen3-VL 8B target on VSI-Bench evaluation scenes; the state enters at layer $p$ and the target computes from there to its top. (a)~Share of the target's own video gain kept with a Qwen3-VL 2B and a Gemma~3 4B source; dashed lines are their per-layer cache maps (\cref{tab:families}). (b)~Share of the target's variance that the hidden map predicts at layer $p$, on held-out calibration videos. From layer 17 the target holds one or two rows of very large norm per video (grey); they carry the fall of this share, and open markers leave them out. \Splice enters at layer 12 (green).}
  \label{fig:depth}
  \vspace{-3pt}
\end{figure}

\Cref{sec:middle} located the loss of the cache map with the target's own cache. Here the splice itself answers the question: we move the entry layer $p$ from 4 to 24, with the target computing from $p$ to its top and, for comparison, a band of 12 layers only; the per-layer cache maps stay fixed and only the hidden map is refitted for each $p$ (\cref{fig:depth}).

\phead{A boundary, not a best layer.}
With the target computing to its top, the entry layer can move freely below one third.
With the Qwen3-VL source, entering at layer 4 or 8 gives 61.7\%, against 60.8\% at layer 12 ($+0.9$ \ci{\textminus 0.1, 2.0}); with the Gemma~3 source, 58.1\% and 57.9\% against 57.4\% ($+0.7$ \ci{\textminus 0.7, 2.2}).
Past one third the handover costs: 4.5 points at layer 16 \ci{2.9, 6.3} and 10.7 at layer 20 \ci{8.5, 12.8} with the Qwen3-VL source, 7.0 \ci{5.1, 9.0} and 12.2 \ci{9.9, 14.6} with Gemma~3.
One third is the latest layer of the sweep at which the handover is free, and the one at which the target computes least; the boundary does not move with the family of the source.
One third is free in every target: on the 40-layer GLM-4.6V-Flash, entering at layer 4 or 9 is level with layer 13, and entering at layer 18, 22 or 27 costs 3.6 to 4.4 points, about two fifths of its video gain; on the 64-layer Qwen3-VL 32B and InternVL3.5 38B the free range is wider, and layers 14, 28 and 36 stay within 0.6 points of layer 21.

\phead{What a late entry costs is the layers it skips.}
If the target computes only 12 layers from $p$ and reads the per-layer map above them, the same sweep is an inverted U for both sources.
With the Qwen3-VL source, layer 12 beats layer 4 by 4.3 points \ci{2.8, 5.8}: an early band ends inside the middle third and leaves the rest of it to the per-layer map.
From layer 16 the two forms of the sweep agree within 0.3 points.
The mapped state is only part of the loss: with the target's own state entering in its place, layer 20 stays 4.5 points \ci{2.4, 6.5} below layer 12, and layer 24 stays 6.5 \ci{4.6, 8.3} below.
A splice at layer $p$ leaves layers 12 to $p-1$ to the per-layer map, and these are layers that have to be computed~\mbox{(\cref{sec:middle})}.

\phead{The target sets the boundary.}
The per-layer cache map shows the boundary without any splice: over the layers of a target, the held-out error of its value map follows one curve for every source, with pairwise correlations of 0.989 to 0.999 for Qwen3-VL 8B and 0.994 for InternVL3.5 8B and for GLM-4.6V-Flash, and for the two targets of the sweep it steps up at layer 16.
The curve comes from unlabeled calibration videos, before any question is asked, and \Splice enters at layer 12, before the step, and computes across it.

\phead{Neither similarity nor predictability marks the boundary.}
For both sources the hidden map predicts the most variance at layer 4, and linear CKA~\cite{kornblith2019similarity} between the two states is highest there, yet entering there gains nothing over layer 12; from layer 16 to layer 20 accuracy falls by 6.1 points with the Qwen3-VL source while the variance predicted, outside the rows of large norm, stays at 0.25.
On MiMo-VL and GLM-4.6V-Flash the variance predicted has no drop, and entering eight or nine layers late still costs 2.3 to 3.6 points.
What limits the entry is what the target still has to compute, not how well its state can be predicted; transfer between text-only language models peaks at a similar depth~\cite{cheng2026platoskey}.

\phead{Small in variance, large in function.}
At layer 12 the hidden map predicts 28\% of the target's variance with the Qwen3-VL source and 22\% with the Gemma~3 source, and the target keeps 97\% and 84\% of its video gain.
By CKA, Gemma~3 and the target share almost nothing at any depth (0.003 at layer 12, against 0.20 for the Qwen3-VL source); by function, the target continues from Gemma~3's state and keeps more than four fifths of its video gain.
What the target needs in order to continue is the part of its state that it shares linearly with the source, and that part is small in variance.

\begin{figure*}[t]
  \centering
  \vspace*{-7pt}%
  \includegraphics[width=\textwidth]{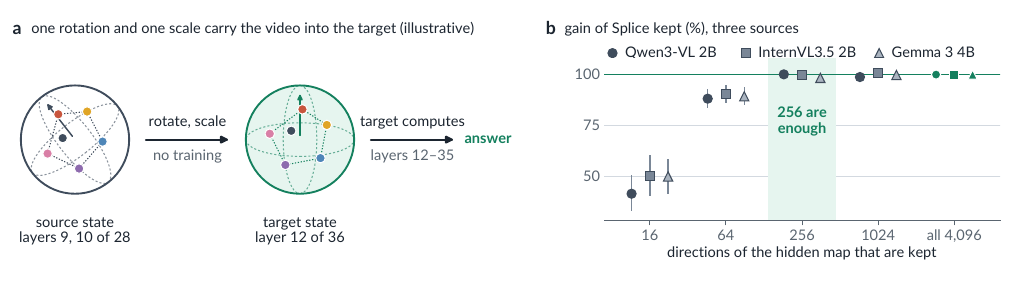}
  \caption{\textbf{What crosses between models is a few directions.}
    (a) Illustration: for three of four sources, one rotation and one scale carry the state of every video row into the target, which then computes from there to its top.
    (b) Share of the gain of the splice over no video that is kept when the hidden map is restricted to its $r$ leading directions; Qwen3-VL 8B target, VSI-Bench evaluation scenes; bars are \mbox{95\% intervals}.}
  \label{fig:rmap}
  \vspace{-8pt}
\end{figure*}

\phead{What crosses is a few directions, and often a rotation.}
We restrict the hidden map to the $r$ leading directions of what it predicts (\cref{fig:rmap}).
With 256 of 4{,}096 directions the splice is within 0.4 points of the full map for all three sources, and with 64 it keeps 88--91\% of its gain.
For the Qwen3-VL, InternVL3.5 and SmolVLM2 sources the map can even be replaced by one rotation and one scale, solved in closed form: 61.3\% against 61.1\%, 57.4\% against 57.1\% and 56.6\% against 55.7\%.
For Gemma~3, whose coordinates differ widely in scale, the same holds once every coordinate is standardized: one rotation and one scale give 56.2\% against 57.4\% for the full map and keep 95\% of its gain.\looseness=-1

\vspace{3pt}
\subsection{A Source Sees More Than It Says}
\label{sec:source}

\begin{table}[t]
  \caption{\textbf{The target answers what the source gets wrong.} Of the $n$ questions that a source answers wrong from the video, the share (\%) that the Qwen3-VL 8B target answers right without the video, with the per-layer map, with \Splice, and from its own view (\emph{own}). A VSI-Bench answer counts as right with a score of at least 0.5.}
  \label{tab:rescue}
  \centering
  \small
  \setlength{\tabcolsep}{4.2pt}
  \begin{tabular}{lrcccc}
    \toprule
    source & \multicolumn{1}{c}{$n$} & no video & per-layer & \Splice & own \\
    \midrule
    \multicolumn{6}{l}{\grp{RoboMME, 1,647 decisions}} \\
    Qwen3-VL 2B    & 264 & 28.0 & 42.0 & \textbf{45.5} & 42.8 \\
    InternVL3.5 2B & 263 & 31.2 & 42.6 & \textbf{44.9} & 43.7 \\
    Gemma 3 4B     & 266 & 32.0 & 42.5 & \textbf{48.1} & 44.7 \\
    \midrule
    \multicolumn{6}{l}{\grp{VSI-Bench, 2,416 questions}} \\
    Qwen3-VL 2B    & 966 & 20.0 & 26.0 & \textbf{36.7} & 39.2 \\
    InternVL3.5 2B & 1,065 & 26.2 & 32.5 & \textbf{43.4} & 50.3 \\
    \bottomrule
  \end{tabular}
  \vspace{-5pt}
\end{table}

\phead{The target beats the source.}
On RoboMME the spliced target is 3.8 to 4.3 points above every source watching the video itself (InternVL3.5: $+3.8$ \ci{2.5, 5.2}; Gemma~3: $+4.0$ \ci{2.7, 5.2}), and the three families end within 0.4 points of one another.
On VSI-Bench the target beats the Qwen3-VL source by 4.4 points \ci{2.5, 6.4}, the InternVL3.5 source by 3.6 \ci{1.0, 6.0} and the SmolVLM2 source by 27.4 \ci{23.6, 31.2}.
A small source from another family thus gives the larger target a view of the video that the target uses better than the source does.\looseness=-1

\phead{The target answers what the source gets wrong.}
\Cref{tab:rescue} takes the questions that each source answers wrong from the video and counts how many the target answers right.
On RoboMME the target gets 28--32\% of them without the video and 45--48\% on the source's state, as many as when it watches the video itself (43--45\%).
On VSI-Bench it answers 36.7\% and 43.4\% of them on the state of the Qwen3-VL and InternVL3.5 sources, against 20.0\% and 26.2\% without the video.
In all five rows the state adds 13.7 to 17.4 points over no video, and every 95\% interval lies above zero: the evidence for these answers is in the source's state, and the source did not use it.
The reverse is rarer: of the questions a source answers right, the spliced target misses 4\% on RoboMME and 16--26\% on VSI-Bench, fewer questions than it recovers.

\subsection{What Each Part Adds}
\label{sec:ablation}

\Cref{tab:ablation} adds the parts of \Splice one at a time.
On VSI-Bench every part adds accuracy, and letting the target compute layers 12--23 from the spliced state is the largest single step, 5.2 points.
On RoboMME no step points the other way; together they add 1.9 points to a per-layer map that already keeps 67\%.

\phead{The top third can be mapped again.}
The target need not run to its top.
In the middle-only variant it computes its middle third and reads the per-layer map above it: on VSI-Bench it then loses 1.3 points with the Qwen3-VL source \ci{0.6, 2.1} and 0.8 to 1.4 with the other three, and on RoboMME and with the other targets of up to 14B parameters it stays within 0.5 points.
The target then runs a third of its layers instead of two thirds, and the source all of its own.
What has to be the target's own is the middle; the layers above it can be predicted again, from a source that has run to its top.
In the 64-layer Qwen3-VL 32B and InternVL3.5 38B the layers that have to be computed reach higher: a band of 21 layers from layer 21 is 5.8 \ci{3.7, 7.9} and 6.3 points \ci{4.1, 8.6} below \Splice, and the target's own state entering that band is level with the mapped one, so the loss is the band's and not the map's; in the 32B the same band from layer 28 is level with \Splice ($+0.1$ \ci{\textminus 1.0, 1.3}), and computing to the top needs no such choice.

\phead{The spliced state carries the video.}
Three controls change only the state that enters at layer 12; the per-layer caches below it stay those of the video.
With the state of another video, accuracy falls by 25.3 points \ci{21.8, 28.8} and ends 11.6 points \ci{8.6, 14.4} below the per-layer map; with the mean state of the map on every row, it falls by 22.2 points \ci{18.9, 25.4}, three quarters of what \Splice gains over no video.
Rotating the state about that mean by a random orthogonal matrix, which keeps every distance between rows, costs 21.0 points \ci{17.8, 24.2}.
The target computes on the content of this video's state, in the coordinates that the linear map found.\looseness=-1

\begin{table}[t]
  \caption{\textbf{Computing the middle is the largest step, and the training-free splice beats trained maps.} Qwen3-VL 2B source, Qwen3-VL 8B target, evaluation sets. Top: each row adds one part to the row above, and $\Delta$ is the change from the row above; in the last row the source stops after a third of its layers. Bottom: per-layer maps trained by distillation (Baton), and $\Delta$ is \Splice minus the row; on VSI-Bench, Baton's target also encodes the last two frames itself. Intervals are 95\%.}
  \label{tab:ablation}
  \centering
  \small
  \setlength{\tabcolsep}{1.8pt}
  \begin{tabular}{@{}lcccc@{}}
    \toprule
    & \multicolumn{2}{c}{VSI-Bench} & \multicolumn{2}{c}{RoboMME} \\
    \cmidrule(lr){2-3} \cmidrule(lr){4-5}
    & acc. & $\Delta$ & acc. & $\Delta$ \\
    \midrule
    per-layer map              & 47.5 & -- & 86.3 & -- \\
    + value rescale            & 52.0 & $+4.5$ \ci{3.2, 5.9} & 86.6 & $+0.3$ \ci{\textminus 0.4, 1.0} \\
    + compute layers 12--23    & 57.1 & $+5.2$ \ci{2.9, 7.4} & 87.5 & $+0.9$ \ci{0.0, 1.8} \\
    + state rescale            & 59.8 & $+2.6$ \ci{1.3, 3.9} & 88.2 & $+0.7$ \ci{0.0, 1.5} \\
    \ours + layers 24--35 (\Splice) & \textbf{61.1} & $+1.3$ \ci{0.6, 2.1} & \textbf{88.2} & $+0.0$ \ci{\textminus 0.3, 0.4} \\
    \midrule
    \multicolumn{5}{l}{\grp{Baton, trained by distillation}} \\
    on other videos            & 53.8 & $+7.3$ \ci{5.4, 9.2} & -- & -- \\
    on in-domain videos        & 54.9 & $+6.2$ \ci{4.2, 8.3} & 86.9 & $+1.3$ \ci{0.2, 2.4} \\
    + in-domain questions      & 57.8 & $+3.3$ \ci{1.3, 5.3} & -- & -- \\
    \bottomrule
  \end{tabular}
  \vspace{-4pt}
\end{table}

\phead{Training-free beats trained.}
Baton~\cite{zhou2026baton} hands a cache over through per-layer linear maps trained by distillation from the target.
\Splice trains nothing and still beats it on both benchmarks: by 6.2 points \ci{4.2, 8.3} on VSI-Bench when Baton is trained on the same calibration videos, and by 1.3 points \ci{0.2, 2.4} on RoboMME, where Baton was developed.
Tuning Baton further with the benchmark's own questions on calibration scenes narrows the gap on VSI-Bench to 3.3 points \ci{1.3, 5.3}.
Training a better per-layer map recovers less than letting the target compute for itself.

\section{Discussion}
\label{sec:discussion}

\phead{A large model need not watch.}
A large model can watch the video itself, and that pass is the reference in every table.
The splice shows that the part of it before the boundary, the vision encoder and, on the video, the first third of its layers, repeats what a 2B model has already computed: with that part replaced by the 2B model's state, InternVL3.5 14B, Qwen3-VL 32B and GLM-4.6V-Flash are level with their own pass (\cref{tab:targets}).
Perception can therefore be small and shared, and the parameters of a large model count in the reasoning that follows.
The pair is also faster than the large model alone: with a Qwen3-VL 2B source, the two models together take 1.76\,s per video, against 1.91\,s for the Qwen3-VL 8B target watching by itself.
Where a small model already watches, as when it answers first and hands the hard questions on~\cite{zhou2026baton}, the target's share is 1.15\,s; spending 0.95\,s to watch half of the frames itself, the target scores 57.5\%, against 61.1\% with the splice.
A caption does not replace the state: reading the 2B model's caption of the history, the 8B model falls below its accuracy without the history on RoboMME~\cite{zhou2026baton}.

\phead{What a splice is good for.}
Every map is solved in closed form on unlabeled videos, so two open VLMs are joined without gradients, labels or access to their training data: on VSI-Bench, all maps for a source are fitted from 133 unlabeled videos in 18 to 61 minutes on two 24\,GB GPUs.
Fewer videos suffice (\cref{tab:ncal}): with 80 of the 133, a Gemma~3 source is level with the full set (56.9 against 57.4), and with 33 it keeps 71\% of the target's video gain.
The videos need not come from the benchmark: with maps fitted on Video-MME videos, the splice reaches 56.9\% on VSI-Bench with the Qwen3-VL source and 49.7\% with Gemma~3, 9.4 and 6.1 points above the per-layer map fitted on VSI-Bench videos.
\emph{One model watches for several.}
What the source computes does not depend on the target or on the question, so one pass over a video serves every target that has a map: a Qwen3-VL 2B source feeds Qwen3-VL 8B and 32B, MiMo-VL and GLM-4.6V-Flash, three of them level with their own pass, and a Gemma~3 4B source three targets (\cref{tab:families,tab:targets}).
\emph{The source can watch frame by frame.}
With a Gemma~3 4B source in which no frame reads another in any layer, the splice loses 1.4 points \ci{0.2, 2.7} and the per-layer map 2.9 \ci{1.4, 4.4}; on object counting the per-layer map falls from 23.3\% to 8.6\% and the splice stays level (61.9 against 61.7).
The target relates the frames itself, so a source can encode them independently of one another.
\emph{The reasoner can be replaced.}
A new target needs its own maps and nothing else; what the source computed from a video stays valid.{\clubpenalty=10000\par}

\begin{table}[t]
  \caption{\textbf{Fewer calibration videos suffice.} VSI-Bench evaluation scenes, Gemma~3 4B source, Qwen3-VL 8B target; every map is refitted on the first $n$ of the 107 fitting scenes, and the same 26 scenes choose the penalty for every $n$, $n{+}26$ videos in all. Accuracy (\%), $\Delta$ and $\kappa$ as in \cref{tab:families}; the last row is the setting of \cref{tab:families}. \Splice stays 12.6 to 15.3 points above the per-layer map for every $n$.}
  \label{tab:ncal}
  \centering
  \small
  \setlength{\tabcolsep}{7.95pt}
  \begin{tabular}{@{}rcccc@{}}
    \toprule
    $n$ & per-layer & \Splice & $\Delta$ & $\kappa$ \\
    \midrule
    7   & 38.2 & \textbf{53.5} & $+15.3$ \ci{12.8, 17.7} & 21\,$\to$\,\textbf{71\%} \\
    13  & 40.4 & \textbf{53.1} & $+12.6$ \ci{10.1, 15.0} & 28\,$\to$\,\textbf{70\%} \\
    27  & 40.7 & \textbf{54.7} & $+14.0$ \ci{11.7, 16.3} & 29\,$\to$\,\textbf{76\%} \\
    54  & 43.2 & \textbf{56.9} & $+13.7$ \ci{11.0, 16.4} & 37\,$\to$\,\textbf{83\%} \\
    107 & 43.6 & \textbf{57.4} & $+13.8$ \ci{11.4, 16.3} & 39\,$\to$\,\textbf{84\%} \\
    \bottomrule
  \end{tabular}
\end{table}

\vspace{4pt}
\section{Conclusion}
\label{sec:conclusion}

Vision-language models from different families share what they perceive and part ways in the computation that follows: they meet in the first third of their depth, where a linear map carries the state of one into another.
What a per-layer cache map loses lies in the target's middle third; a target that receives a source's hidden state at the start of that third and computes from there keeps most of what watching the video would give it, without any training and without seeing a pixel, while the source runs a third of its layers.
Where the handover can happen is the target's to decide: anywhere in its first third at no cost, and later only at a price.
Perception and reasoning therefore need not come from the same model: a small model from one family can watch, and a larger model from another can think about what it saw.

\phead{Limitations.}
We study video question answering with targets of up to 38B parameters; other tasks remain to be measured, and so does where the boundary lies in the largest targets.
The source and target see the same frames, and the maps are fitted on unlabeled videos run through both models once per pair.

\pagebreak%
\clearpage%
\bibliography{main}
\bibliographystyle{icml2027}

\end{document}